\documentclass[letterpaper]{article} % DO NOT CHANGE THIS
\usepackage[preprint]{aaai2027}
\copyrighttext{Author's accepted manuscript for the 41st AAAI Conference on Artificial Intelligence (AAAI-27).}
\usepackage[hyphens]{url} % DO NOT CHANGE THIS
\usepackage{graphicx} % DO NOT CHANGE THIS
\usepackage{natbib} % DO NOT CHANGE THIS
\usepackage{caption} % DO NOT CHANGE THIS
\usepackage{amsmath,amssymb}
\usepackage{booktabs}
\usepackage{array}
\usepackage{cleveref}

\graphicspath{{figures/}}

\title{Training-Free Exact-Budget Haar-Guided Allocation with Graph Conditioning for Two-Stage Image Compressive Sensing}
\author{Jin Zhang\corresponding}
\affiliations{School of Computer Science, Peking University\\
jinzhang@stu.pku.edu.cn}

\begin{document}
\maketitle

\begin{abstract}
Two-stage adaptive block compressive sensing first acquires a uniform prefix and then allocates the remaining measurements across blocks. We introduce Haar-guided rate--distortion allocation (Haar-RD), a training-free allocator for frozen all-rate neural hosts. From the prefix reconstruction alone, Haar-RD maps multiscale activity to a bounded power-law distortion surrogate and deterministically computes integer row counts. The solver handles zero-activity and capacity-saturation cases, preserves the image-level budget exactly, and reuses the host's nested sensing prefixes. Graph-conditioned rate--distortion allocation (GCRD) discounts Haar difficulty by median-normalized inter-block similarity. Setting its graph exponent to zero recovers Haar-RD exactly, yielding a controlled test of graph conditioning.
On four center-cropped held-out benchmarks with one frozen CASNet checkpoint, Haar-RD improves PSNR over learned saliency, a three-seed learned marginal-gain control, and matched MB-RACS-CR and SOE-ACS adaptations by $1.559$, $0.575$, $0.213$, and $1.081$ dB, respectively. With one rate-independent graph tuple $(T,\eta)$ selected only on Kodak24, GCRD adds $0.097$ dB over Haar-RD (paired image-cluster 95\% CI $[0.084,0.111]$). The mean gain remains positive for all three CASNet checkpoints, all 12 host--dataset pairs across three hosts, and a padding-free test on previously unused Manga109. A prefix non-identifiability result precludes universal identification of withheld responses from any deterministic prefix statistic. A constructed stress test realizes this boundary: repetition changes allocation without a reliable reconstruction gain, while unique periodic content also loses rows. Haar-RD is therefore the primary method; GCRD is a consistent but distribution-dependent extension on the tested hosts.
\end{abstract}

\section{Introduction}
Block-wise adaptive compressive sensing (CS) asks where a fixed measurement budget should be spent. Two-stage systems first acquire a uniform prefix and then decide which blocks receive the remaining sensing rows. CASNet \cite{casnet}, for example, derives a saliency map from its coarse reconstruction. Saliency measures local activity, but the allocation target is the marginal reconstruction benefit of another row. Repeated texture exposes this mismatch: a block may contain strong high-frequency structure yet resemble many other blocks, suggesting---but not guaranteeing---that additional rows are less valuable there.

We study this question without changing the sensing matrix or reconstructor. Haar-RD computes multiscale activity from the first-stage reconstruction and allocates the residual budget by solving a bounded power-law surrogate. Both stages use non-overlapping segments of the host's nested sensing prefix, and deterministic projection preserves the requested global count exactly. The allocator has no learned parameters, accesses neither the source image nor extra probe measurements, and requires no host retraining. We then test whether inter-block similarity adds value after controlling for local difficulty. GCRD builds a non-local graph from the same prefix reconstruction and discounts the Haar coefficient by graph strength. Crucially, similarity is treated only as a testable proxy for substitutability, not as an estimate of conditional uncertainty.

Our contributions are threefold. First, we formulate prefix-only allocation on nested neural hosts as a bounded surrogate optimization problem, cover its zero and saturation branches, and give a deterministic integer projection that preserves the exact global budget. Haar-RD therefore needs no source image, side information, allocator training, or host retraining. Second, GCRD provides a controlled test of non-local similarity: $\eta=0$ recovers Haar-RD exactly, so the contrast changes only graph conditioning. A non-identifiability result also states what no deterministic prefix-only statistic can guarantee. Third, a strictly paired evaluation separates allocator, checkpoint, host, padding, and interpretation effects. It compares against learned and recent analytic controls on four held-out benchmarks, then tests checkpoint and host transfer, padding sensitivity, and a constructed counterexample without hiding unfavorable cells.

\section{Related Work}
Learned image CS has progressed from direct CNN recovery \cite{ReconNet} to optimization-inspired unfolding \cite{ISTA-Net,ISTA-NET++,COAST,AMP-Net,CSNet+,MADUN,MAPUN}. More recent systems incorporate transformers, multiscale processing, homotopy continuation, manifolds, fixed-point continuous unrolling, or multiple hypotheses \cite{TransCS,CSformer,DPA-Net,MR-CCSNet,FSOINET,MAC-Net,OCTUF,HUNet,MPDUN,UFCNet,MHCDUN}. These methods primarily improve reconstruction for a given measurement pattern. Adaptive CS instead asks where measurements should be acquired.

BCSNet \cite{BCSNet}, saliency allocation \cite{Saliency-basedCS}, and CASNet \cite{casnet} distribute rows spatially; related approaches learn sensing matrices or block counts \cite{acs_sensing_matrix,acs_image_block_2,acs_image_block}, while feedback methods revise allocations over multiple stages \cite{Cascaded,AdaCS}. Measurement-domain edge allocation already uses an initial uniform subrate before adding rows to complex blocks \cite{MeasurementEdge2015}. SIB-ACS estimates error reduction from new measurements \cite{SIBACS}; MB-RACS maps DCT sparsity to a compressed-sensing measurement bound \cite{MBRACS}; and SOE-ACS estimates block sparsity orders from an initial prefix \cite{SOEACS}. Thus neither two-stage allocation nor prefix-derived structure is new by itself.

Wavelet-guided allocation, reverse water-filling, and distortion minimization also have direct precedents. SWT-BCS-SPL allocates block rates from source-image wavelet coefficients and transmits the block measurement counts \cite{WaveletACS2015}. Sample--distortion theory derives bandwise reverse water-filling from wavelet statistics \cite{SampleDistortion}. Most closely, \citet{DistortionBCS2022} use initial measurements and a trained network to predict per-block distortion-curve parameters before analytic continuous-rate adjustment. Training-free edge allocation has also been attached to a CASNet host while reading the source image \cite{EdgeCASNet2024}. Our setting combines constraints not jointly addressed by these precedents: a frozen nested neural host, prefix-only information, no transmitted count map, and an exact integer image budget. Haar-RD turns the shared prefix reconstruction into a bounded count map that the acquisition controller and decoder can reproduce independently, without allocator or host training. GCRD then tests whether normalized non-local similarity complements local difficulty \cite{bm3d,nonlocalmeans_lowrank,nonlocalmeans_wavelet,block_matching}, without equating similarity with reconstructive substitutability.

\section{Method}
\subsection{Haar Difficulty and Graph Conditioning}
Let an image contain $P$ non-overlapping blocks of $N=32^2$ pixels. For a requested sampling rate $r\in(0,1]$, the average row count is $q=\lceil rN\rceil$. A uniform first stage acquires $q_0=\lceil\theta q\rceil$ rows per block; the frozen all-rate host then reconstructs coarse blocks $\widehat{\mathbf{x}}_i$. The second-stage budget is $B=P(q-q_0)$ and the per-block capacity is $C=N-q_0$, so $0\le B\le PC$. The allocator uses neither the original image nor extra probe measurements and updates no model parameters.

For the three-level Haar high-pass coefficients $W_\ell\widehat{\mathbf{x}}_i$ with $n_\ell$ coefficients, define structural difficulty
\begin{equation}
h_i=\sum_{\ell=1}^{3}\frac{\|W_\ell\widehat{\mathbf{x}}_i\|_1^2}{n_\ell}.
\label{eq:haar-difficulty}
\end{equation}
For flattened coarse blocks and the unit input dynamic range, the PSNR-like pairwise similarity is
\begin{equation}
S_{ij}=-\frac{10}{\ln 10}\ln\!\left(
\max\!\left[\frac{\|\widehat{\mathbf{x}}_i-\widehat{\mathbf{x}}_j\|_2^2}{N},\epsilon_d\right]
\right),\quad i\ne j.
\label{eq:similarity}
\end{equation}
We aggregate above-threshold edges and normalize within each image:
\begin{equation}
\begin{aligned}
u_i&=\sum_{j\ne i}[S_{ij}-T]_+,\\
s&=\operatorname{median}\{u_i:u_i>0\},\qquad
\bar u_i=u_i/\max(s,\epsilon_s).
\end{aligned}
\label{eq:normalized-strength}
\end{equation}
Here $T$ is measured in dB and $\eta\ge0$. We use $\epsilon_d=10^{-10}$, $\epsilon_s=10^{-12}$, and set $s=1$ if no positive edge exists. The graph-conditioned coefficient is
\begin{equation}
\kappa_i=h_i(1+\bar u_i)^{-\eta}.
\label{eq:gcrd-kappa}
\end{equation}
Using $\kappa_i=h_i$ in the bounded optimizer and exact projection below defines our primary \emph{Haar-RD allocator}. The Haar transform and wavelet-guided allocation are standard; our contribution is the bounded prefix-only formulation and its deterministic realization over a frozen host's nested sensing rows. Repeated high-frequency texture can have large $h_i$ while receiving a smaller coefficient when its coarse block has many strong graph matches. This is a distribution-dependent hypothesis, not a consequence of the surrogate. The proposition below rules out a universal prefix-only guarantee, and the constructed stress test probes one concrete failure mode. Setting $\eta=0$ removes the discount and yields Haar-RD exactly.

\paragraph{Proposition (prefix non-identifiability).}
Let $A_0$ contain the shared prefix and $A_{\rm rem}$ the unused nested rows. If $\operatorname{rank}([A_0;A_{\rm rem}])>\operatorname{rank}(A_0)$, no deterministic prefix statistic identifies every withheld response. Indeed, the rank condition gives $v\in\ker A_0$ with $A_{\rm rem}v\ne0$. For an interior-valued block $x$ and sufficiently small $\alpha$, $x$ and $x+\alpha v$ are both valid and have identical prefix data, coarse reconstructions, Haar scores, graph strengths, and allocations, but different withheld responses. \hfill$\square$ This rules out universal identification, not average predictive value on natural images.

\subsection{Exact Budget Allocation}
We use the following separable power law as a surrogate for residual distortion after assigning $m_i$ second-stage rows:
\begin{equation}
\min_{\mathbf m}\ \sum_{i=1}^{P}\frac{\kappa_i}{(m_i+\delta)^\beta},
\quad \text{s.t.}\quad \sum_i m_i=B,\quad 0\le m_i\le C.
\label{eq:gcrd-objective}
\end{equation}
Here $m_i$ is the residual second-stage count and $\delta$ regularizes the zero-increment boundary; the first stage affects the observed $\kappa_i$. ``Rate--distortion'' refers here to optimizing this monotone surrogate under a rate budget, not to a calibrated host error curve or the Shannon rate--distortion function. We use $(\beta,\delta)=(2,1)$ throughout and select one rate-independent $(T,\eta)$ on validation data.

\paragraph{Proposition 1 (bounded continuous solution).}
Let $I_+=\{i:\kappa_i>0\}$ and assume the feasible budget $0\le B\le PC$. For $\beta,\delta>0$, \cref{eq:gcrd-objective} is convex. If $I_+\ne\emptyset$ and $0<B<C|I_+|$, one optimum is
\begin{equation}
m_i^*(\lambda)=\operatorname{clip}\!\left[
\left(\frac{\beta\kappa_i}{\lambda}\right)^{1/(\beta+1)}-\delta,0,C\right],
\label{eq:gcrd-waterfill}
\end{equation}
where scalar bisection finds the budget-satisfying $\lambda>0$ and $m_i^*=0$ for $i\notin I_+$. For $B=0$, all coordinates are zero. For $B\ge C|I_+|$, every positive-coefficient coordinate saturates at $C$ and any feasible split of the residual $B-C|I_+|$ over zero-coefficient coordinates is optimal. If $I_+=\emptyset$, every feasible allocation is optimal. In the non-unique cases we use an equal continuous split over the zero-coefficient coordinates before raster-stable integer projection. This convention is part of the algorithm, not an unreported numerical floor.

To verify all branches, $D_i''(m)=\beta(\beta+1)\kappa_i(m+\delta)^{-\beta-2}\geq0$. On an interior positive coordinate, KKT stationarity gives $-\beta\kappa_i(m_i+\delta)^{-\beta-1}+\lambda=0$; applying the box constraints gives \cref{eq:gcrd-waterfill}. Its summed right-hand side is continuous and decreasing from $C|I_+|$ to zero, so the stated interior-budget branch has a budget-satisfying multiplier. A zero-coefficient coordinate cannot receive rows while a positive coordinate is unsaturated: transferring a sufficiently small amount to the latter strictly decreases the objective. Hence all positive coordinates saturate before a residual can be placed on zeros, while the objective is indifferent to its split there. This proves the remaining cases without perturbing $\kappa_i$.

\paragraph{Proposition 2 (integer projection).}
Floor $\mathbf m^*$ and assign remaining rows to the largest feasible fractional parts. The result $\widehat{\mathbf m}$ is integer feasible, $\|\widehat{\mathbf m}-\mathbf m^*\|_\infty<1$, and
\begin{equation}
0\le D(\widehat{\mathbf m})-D(\mathbf m^*)
\le\sum_i\frac{\beta\kappa_i}{\delta^{\beta+1}}|\widehat m_i-m_i^*|.
\label{eq:integer-gap}
\end{equation}
Because $B$ is integer, the remainder $R=B-\sum_i\lfloor m_i^*\rfloor$ is an integer equal to the sum of fractional parts. Capacity-saturated coordinates have zero fractional part, and at least $R$ feasible coordinates have a positive part; incrementing the largest $R$ therefore preserves bounds and the exact sum. Every coordinate is a feasible floor or ceiling of $m_i^*$, which proves the infinity bound. The mean-value theorem and $|D_i'(m)|\leq\beta\kappa_i/\delta^{\beta+1}$ give \cref{eq:integer-gap}. Stable raster-order ties make the projection deterministic but do not affect the guarantees. The first stage uses rows $1{:}q_0$ and the second uses rows $q_0{+}1{:}q_0{+}\widehat m_i$ of the same host matrix. In our protocol, the decoder recomputes the allocation from first-stage measurements, so no rate map or side information is transmitted.

\subsection{Comparative Statics and Boundary Semantics}
For any two unsaturated positive coordinates in the same solution, stationarity gives
\begin{equation}
\frac{m_i^*+\delta}{m_j^*+\delta}
=\left(\frac{h_i}{h_j}\right)^{1/(\beta+1)}
\left(\frac{1+\bar u_i}{1+\bar u_j}\right)^{-\eta/(\beta+1)}.
\label{eq:relative-allocation}
\end{equation}
Thus graph conditioning acts on \emph{relative} shifted allocation through exponent $-\eta/(\beta+1)$. Blocks with equal Haar difficulty receive fewer rows when their normalized graph strength is larger; multiplying every positive $h_i$ by the same positive constant leaves the continuous allocation unchanged because the common factor is absorbed by $\lambda$. Caps and zeros make this relation piecewise rather than global, which is why the implementation solves the bounded problem instead of normalizing a closed-form score.

Zero coefficients are not merely a mathematical corner case. A constant coarse image gives $h_i=0$ for every block, while a partly flat image produces a mixture of zero and positive coordinates. If the positive coordinates can absorb the budget, assigning a row to a zero coordinate while one is unsaturated is strictly suboptimal. Once all positives reach capacity, however, the objective is exactly indifferent to the residual placement. The deterministic equal-split/raster convention selects one member of this optimal set and keeps repeated runs identical. Replacing zeros by an undocumented positive floor would instead alter the stated objective, especially when the requested budget exceeds positive-coordinate capacity.

\begin{table}[t]
\centering
\small
\setlength{\tabcolsep}{2.5pt}
\begin{tabular}{@{}rp{0.87\linewidth}@{}}
1. & Set $q_0=\lceil\theta q\rceil$ and reconstruct all blocks from the shared prefix. \\
2. & Compute three-level Haar difficulty $h_i$; for GCRD, also compute exact chunked similarities $S_{ij}$. \\
3. & Set $\kappa_i=h_i$ for Haar-RD; for GCRD, form $\bar u_i$ and set $\kappa_i=h_i(1+\bar u_i)^{-\eta}$. \\
4. & Apply Proposition 1, including the explicit zero-$\kappa$ branches. \\
5. & Project by stable largest remainder to obtain exact integer increments $\widehat m_i$. \\
6. & Acquire the next $\widehat m_i$ nested rows per block and run the frozen final decoder. \\
\end{tabular}
\caption{Inference-only Haar-RD/GCRD for a requested count $q$. Every operation is deterministic; steps 2--5 use only the first-stage reconstruction, and $\eta=0$ gives Haar-RD.}
\label{tab:gcrd-algorithm}
\end{table}

\subsection{Acquisition Semantics and Design Choices}
The decoder and a programmable sensing controller compute the same coarse reconstruction from the first-stage measurements; this shared frozen reconstruction capability is a deployment requirement. Haar-RD changes only which unused sensing rows are requested, while GCRD additionally computes the same graph at both endpoints. A block assigned $q_0+\widehat m_i$ rows always uses a prefix of the host matrix; neither allocator synthesizes measurements or changes the learned inverse. In Table~\ref{tab:gcrd-algorithm}, the host supplies sensing and reconstruction; Haar-RD/GCRD supply integer counts. Their counts pass through identical prefix, projection, and decoder code.

Coarse reconstructed blocks, unlike host-specific measurement vectors, share a spatial coordinate system. The factor $1/n_\ell$ in \cref{eq:haar-difficulty} removes one factor of scale cardinality from each squared $\ell_1$ term; it attenuates rather than eliminates scale dependence. Median graph normalization makes $\eta$ act on within-image relative strength across image sizes and hosts, but it cannot remove erroneous matches; the exact $\eta=0$ control below tests that limitation.

For numerical reproducibility, pairwise squared distances are evaluated as $\|x_i\|^2+\|x_j\|^2-2x_i^\top x_j$ in query chunks. The implementation retains coarse blocks, one $c\times P$ distance slab, graph strengths, and best-match indices, but never materializes a $P\times P\times N$ difference tensor. Chunk size affects scheduling only: full-query and $c=2$ tests must produce elementwise identical strengths and final integer counts. The two explicit scale floors in \cref{eq:similarity,eq:normalized-strength} are the only numerical floors; no positive floor is applied to $\kappa_i$.

\section{Evaluation Design}
\subsection{Parameter Selection and Pairing}
The primary host is CASNet trained independently for 120 epochs at seeds 0, 1, and 2 across nominal rates $\{1,4,10,25,30,40,50\}\%$, using the same canonical sensing initialization and training protocol. Seed 0 supplies the allocator-selection grid; seeds 1/2 are checkpoint-robustness tests and never affect the chosen parameters. We retain the host's first-stage fraction $\theta=0.2822$. The complete seed-0 allocator comparison center-crops every image to multiples of 32 before sensing and uses no padding. The separately reported checkpoint and host robustness studies use a common padded evaluation configuration, with metrics excluding padded support. Within each evaluation configuration, every paired allocator uses the same sensing matrix, coarse reconstruction, prefix convention, final reconstructor, evaluated support, and image order. Except for the explicitly identified Learned-MG control, there is no allocator-specific training. Each checkpoint--dataset--rate--allocator cell is one deterministic inference run. With only three host training runs, we report per-seed means and their range rather than infer a training-seed confidence interval.

Kodak24 \cite{Kodak24} is the sole selection dataset for the graph parameters $(T,\eta)$. We evaluate all 84 combinations of $T\in\{26,28,30,32,34,36\}$ dB and $\eta\in\{0,.25,.5,.75,1,1.5,2,3,4,5,6,8,12,16\}$ with $(\beta,\delta)=(2,1)$. Selection first averages the seven rates within each image and then averages images. The prespecified one-standard-error rule considers positive-$\eta$ candidates within one paired-image standard error of the grid best, then minimizes $\eta$ and $|T-30|$ in that order. The grid best is $(32,12)$; the rule selects $(T,\eta,\beta,\delta)=(32,5,2,1)$. As an internal stability check, four-fold image cross-validation reruns the complete selection rule on three folds and evaluates the fourth, keeping all rates of an image together. Every held-out fold is positive; pooling the 24 out-of-fold image effects gives a mean of $+0.102$ dB and a 95\% CI of $[+0.049,+0.152]$. This is validation evidence only; test sets and host-transfer results never alter the selected tuple.

\paragraph{Selection behavior.}
The grid contains a broad positive plateau rather than a sharp optimum. The selected $(32,5)$ configuration is only 0.0113 dB below the $(32,12)$ grid best and gains 0.114 dB over Haar-RD on Kodak24 (paired 95\% CI $[0.074,0.155]$). This supports a conservative rate-independent setting but is not counted as held-out test evidence; the full grid and fold records remain in the audit package.

The test sets are CBSD68 (68 images) \cite{CBSD68}, DIV2K validation (100) \cite{DIV2k}, OST300 (300) \cite{OST300}, and PIRM-HR (100) \cite{PRIM}; together they span compact natural images, high-resolution scenes, and texture-heavy content. All four are isolated from training and parameter selection: only Kodak24 enters the 84-point graph grid. RGB inputs are converted to OpenCV YCrCb luminance and scaled to $[0,1]$. PSNR is $10\log_{10}(1/\mathrm{MSE})$; SSIM follows \citet{SSIM2004} via scikit-image's \texttt{structural\_similarity} with \texttt{data\_range=1}. PSNR is primary because all frozen hosts are optimized for pixel fidelity; SSIM is a secondary structural check. Each dataset--rate cell averages images, each dataset mean weights the seven rates equally, and the four-set mean weights datasets equally. Confidence intervals use paired percentile image-cluster bootstraps: an image and all seven rates form one resampling unit. We use 20,000 draws with bootstrap seed 27.

Each allocator contrast is strictly paired. Within a host and boundary protocol, Haar-RD and GCRD use the same checkpoint, image support, requested count, sensing matrix, and deterministic first-stage reconstruction. Their difference is formed per image and rate before aggregation. Clustering all rates of an image prevents seven correlated reconstructions from being treated as independent samples; stratifying by dataset preserves equal-dataset weighting inside each bootstrap draw. The intervals summarize image-level variation on these fixed benchmarks, not dataset-sampling or training-seed uncertainty. Checkpoint robustness is therefore reported separately through the observed means and range of three training runs.

\subsection{Context under a Common Training Budget}
Table~\ref{tab:common-120-e2e} provides system-level context under a common training budget. Complete systems use the same 25,600 T91+Train400 patches with $32\times32$ sensing, batch 16, Adam/$\ell_1$, 120 epochs (192,000 updates), and one checkpoint jointly trained across randomly sampled $q$. SIB-ACS \cite{SIBACS} is an \emph{official-code adaptation}: released phase 9 is retained, but its fixed 2\% prefix becomes $\min(20,q)$ for all-rate training. RF-CACS \cite{Cascaded} is a \emph{paper-architecture reimplementation}, not an official reproduction: the published ScoreNet/MGSANet is reconstructed with a nested $32\times32$ sensing interface. GCRD adds no training to CASNet. Equal-dataset means are 31.48/29.89/29.48/33.08 dB for CASNet/SIB-ACS/RF-CACS/GCRD. Because interface adaptations may affect each system differently, this table is contextual rather than a state-of-the-art ranking or allocator-only ablation. Shared-decoder two-stage retraining of the RF-CACS and SIB-ACS allocation modules remains future work.

\begin{table}[t]
\centering
\small
\setlength{\tabcolsep}{2.5pt}
\begin{tabular}{lccccc}
\toprule
System & CBSD & DIV2K & OST & PIRM & Mean \\
\midrule
CASNet & 30.61 & 33.65 & 30.05 & 31.59 & 31.48 \\
SIB--ACS$^{\dagger}$ & 29.30 & 32.09 & 28.39 & 29.79 & 29.89 \\
RF--CACS$^{\ddagger}$ & 29.08 & 30.91 & 28.36 & 29.57 & 29.48 \\
GCRD/CASNet & 32.13 & 35.60 & 31.70 & 32.88 & 33.08 \\
\bottomrule
\end{tabular}
\caption{Common 120-epoch end-to-end PSNR (dB), averaged over seven rates. Mean weights the four fixed evaluation sets equally. $\dagger$: official-code adaptation; $\ddagger$: paper-architecture reimplementation. GCRD reuses CASNet with no allocator training.}
\label{tab:common-120-e2e}
\end{table}

\subsection{Matched Allocator Comparison}
The matched comparison changes only the allocation rule: every method obeys the same integer total and per-block capacity and uses the same frozen decoder. Uniform splits rows equally, CASNet uses its learned score, and Haar-RD/GCRD use the rules above. Learned-MG is a 357,121-parameter fully convolutional control that reads the same coarse reconstruction and rate, predicts block logits, and uses the same integer projection. Its offline marginal-gain targets come only from the 25,600 T91+Train400 training patches; each of three seeds runs for a fixed 20,000 steps without validation, early stopping, checkpoint selection, Kodak24, or test data.

Two analytic baselines are adapted to the same prefix interface. MB-RACS-CR applies MB-RACS's fitted rate--sparsity curve, DCT sparsity counts, and blockwise $k_i\log(N/k_i)$ bound to the shared first-stage reconstruction \cite{MBRACS}. Native MB-RACS-1S instead reads source-image DCT coefficients and is excluded from the prefix-only table. SOE-ACS reads the shared first-stage measurements, estimates residual variance, fits Gaussian-prior orders at the extreme blocks, interpolates them by cosine similarity, and solves its measurement inequality \cite{SOEACS}; we replace its fixed $22/64$ pilot and mean row with $q_0/q$ and a least-squares constant response. The native audit reproduces MB-RACS-1S's budget and heatmap rank (Spearman $0.9988$), whereas SOE-ACS omits its matrix seed and no single swept seed matches all five published rates. We therefore compare matched allocation rules, not native reconstructors or a post-hoc SOE match.

\begin{table*}[t]
\centering
\small
\setlength{\tabcolsep}{3.2pt}
\begin{tabular}{lrrrrrrrrl}
\toprule
Allocator & CBSD68 & DIV2K & OST300 & PIRM & Mean & $\Delta$PSNR & SSIM & $\Delta$SSIM & 95\% CI \\
\midrule
Uniform & 30.591 & 33.612 & 30.031 & 31.519 & 31.438 & -1.351 & 0.8507 & -0.0040 & [-1.470,-1.241] \\
CASNet learned saliency & 30.526 & 33.509 & 29.659 & 31.228 & 31.231 & -1.559 & 0.8449 & -0.0097 & [-1.690,-1.436] \\
MB--RACS-CR & 31.525 & 35.101 & 31.209 & 32.473 & 32.577 & -0.213 & 0.8560 & +0.0013 & [-0.276,-0.165] \\
SOE--ACS & 30.725 & 34.225 & 30.220 & 31.664 & 31.709 & -1.081 & 0.8508 & -0.0039 & [-1.160,-1.005] \\
Learned-MG & 31.237 & 34.616 & 30.821 & 32.184 & 32.214 & -0.575 & 0.8535 & -0.0011 & [-0.633,-0.524] \\
Haar-RD (ours; $\eta=0$) & 31.627 & 35.474 & 31.420 & 32.637 & 32.790 & 0.000 & 0.8547 & 0.0000 & reference \\
GCRD (ours) & 31.703 & 35.579 & 31.538 & 32.725 & 32.887 & +0.097 & 0.8549 & +0.0002 & [+0.084,+0.111] \\
\bottomrule
\end{tabular}
\caption{Complete crop32 matched-allocator comparison on one frozen CASNet checkpoint. Every image is center-cropped to multiples of 32 before sensing, allocation, and scoring, so neither the budget nor the metric includes synthetic padding. Dataset columns and Mean are seven-rate PSNR (dB); the overall mean weights datasets equally. The final interval is for $\Delta$PSNR versus Haar-RD. Learned-MG averages three frozen allocator seeds.}
\label{tab:gcrd-allocator-comparison}
\end{table*}

\begin{figure*}[t]
    \centering
    \includegraphics[width=\textwidth]{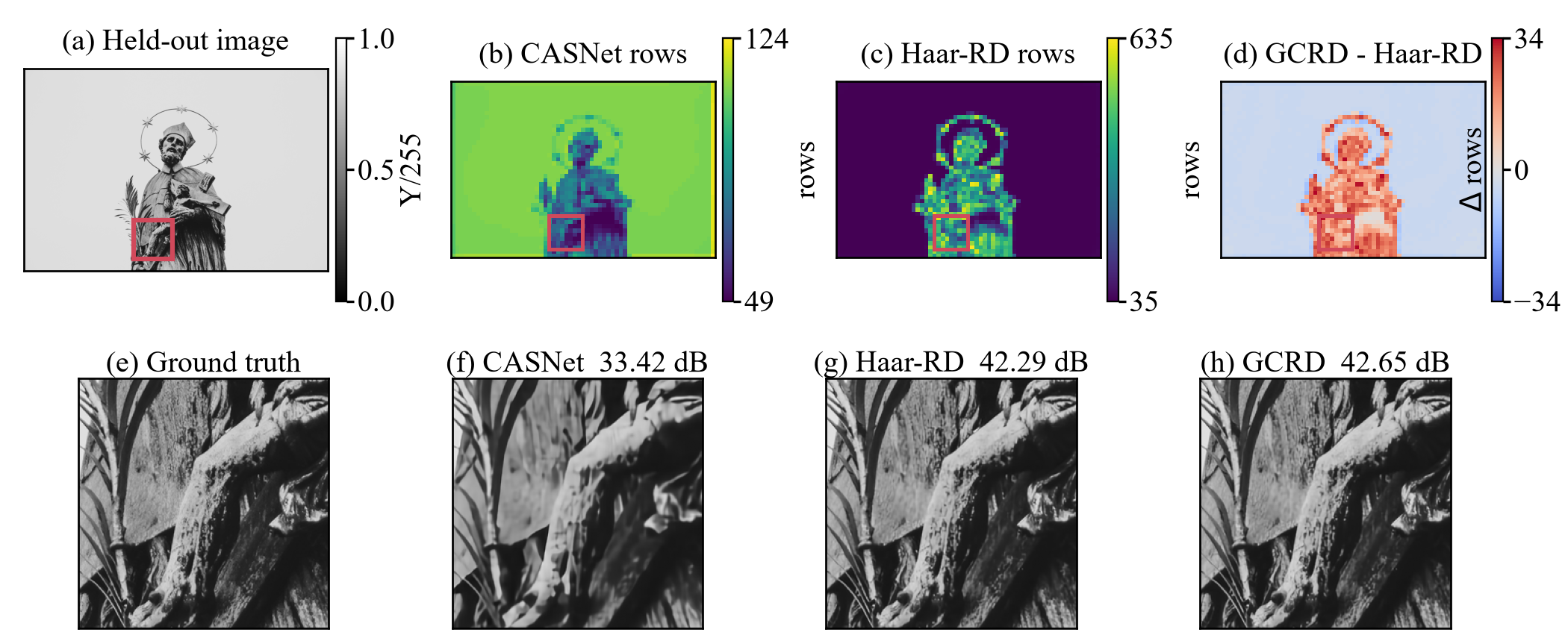}
    \caption{Allocation and reconstruction on center-cropped held-out DIV2K 0868 at 10\% sampling. Top: input, independently scaled CASNet and Haar-RD row maps, and the signed per-block difference GCRD minus Haar-RD. The difference sums to zero and is not an absolute allocation map; every method uses exactly 272,538 rows. Bottom: the marked detail; titles give full-image PSNR.}
    \label{fig:gcrd-visual}
\end{figure*}

\Cref{tab:gcrd-allocator-comparison} supports two nested claims without allocating or scoring synthetic padding. First, Haar-RD reaches 32.790 dB, improving over CASNet saliency, Learned-MG, MB-RACS-CR, and SOE-ACS by 1.559, 0.575, 0.213, and 1.081 dB, respectively; every paired PSNR interval excludes zero. MB-RACS-CR retains higher mean SSIM. These controls support Haar-RD on this matched host; they do not imply that analytic allocation is generally superior to learned allocation. Second, GCRD reaches 32.887 dB. Because Haar-RD is exactly the $\eta=0$ control, the $+0.097$ dB gain (CI $[+0.084,+0.111]$) isolates graph conditioning rather than the Haar statistic or budget solver. \Cref{fig:gcrd-visual} shows the corresponding allocation and image detail under the same center-cropped protocol.

\subsection{Robustness Across Checkpoints and Hosts}
\begin{figure*}[t]
    \centering
    \includegraphics[width=\textwidth]{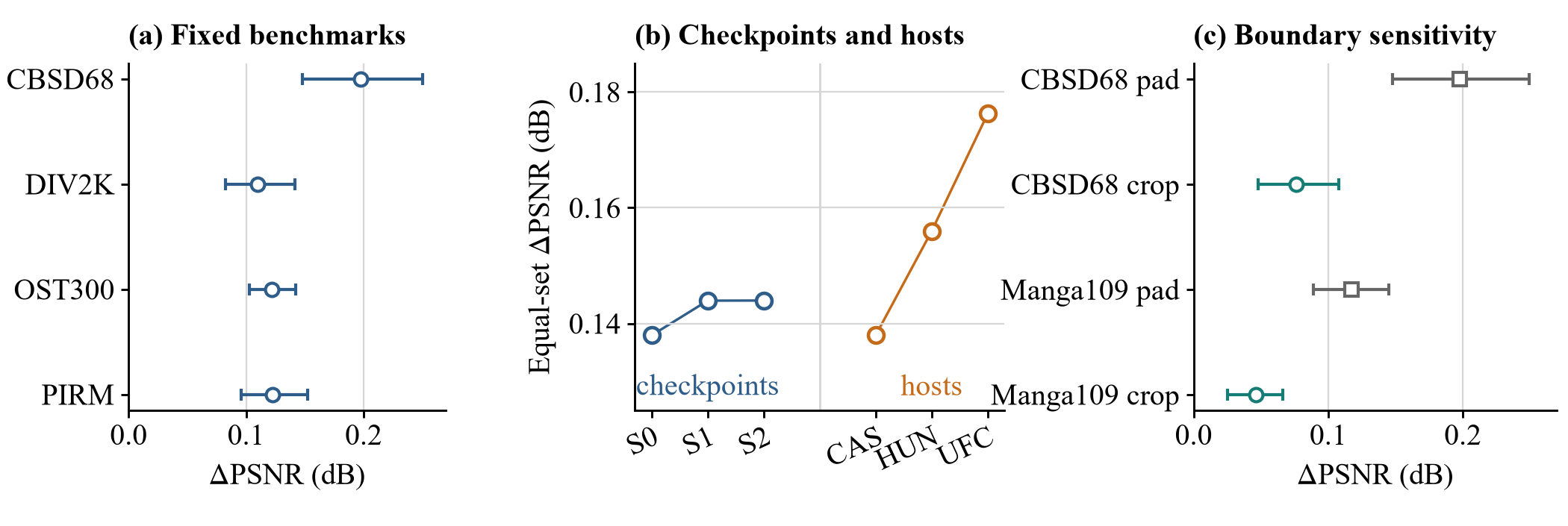}
    \caption{Paired robustness and boundary results. (a) GCRD minus Haar-RD PSNR on four evaluation benchmarks under the padded checkpoint configuration; bars are image-cluster 95\% CIs over seven rates. (b) Equal-dataset gains for three independently trained CASNet checkpoints (S0--S2) and three frozen hosts (CASNet, HUNet, and UFC-Net), also using their padded configurations. (c) Boundary study on CBSD68 and previously unused Manga109 using the reported Pad/Crop configurations; Crop excludes padded support.}
    \label{fig:gcrd-key-findings}
\end{figure*}

Under the padded checkpoint-robustness protocol, the per-dataset effects in \cref{fig:gcrd-key-findings}(a) are positive on all four benchmarks. GCRD improves over Haar-RD in 27 of 28 dataset--rate cells; the exception is CBSD68 at 1\%, where it loses 0.172 dB. At this rate, the first stage provides only four rows per block, so every graph match is inferred from the weakest prefix in the study. Fixed graph conditioning therefore need not help in the lowest-rate regime; we retain the negative cell rather than introduce a post-hoc rate exception. Because Haar-RD is exactly $\eta=0$, this comparison isolates graph conditioning from the structural statistic and budget solver.

All three independently trained checkpoints improve, with a three-seed mean of $+0.142$ dB and a per-seed range of $[+0.138,+0.144]$ dB, passing the reported checkpoint criterion. All 12 seed--dataset paired image-cluster intervals exclude zero. The worst equal-dataset seed--rate point is seed 0 at 1\% ($+0.010$ dB); individual CBSD68 1\% effects remain negative. We report these three runs directly and do not construct a training-variance interval from them.

The same tuple is applied without calibration to frozen HUNet and UFC-Net hosts, retaining their native $128\times128$ tiled reconstruction and padding. For each image and rate, both allocators share one merged full-image coarse reconstruction and global allocation before the count map is split back into native tiles. This pairing controls padding and coarse inference while preserving the global exact budget.

Figure~\ref{fig:gcrd-key-findings}(b) extends the same paired test to every host, dataset, and rate. All 12 host--dataset PSNR means are positive, and all 12 image-cluster intervals exclude zero. Equal-dataset PSNR gains are $+0.138$, $+0.156$, and $+0.176$ dB for CASNet, HUNet, and UFC-Net; the corresponding SSIM gains are $+0.0011$, $+0.0017$, and $+0.0023$. Eleven of 12 SSIM intervals exclude zero; UFC-Net on DIV2K is the exception ($+0.00024$, CI $[-0.00004,+0.00051]$). The weakest host--rate mean is CASNet at 1\% ($+0.0096$ dB), and individual low-rate cells can still be negative because the coarse prefix is least reliable there. Because sensing and reconstruction weights differ, the host ordering is descriptive: the result establishes retention on these three hosts, not generalization to arbitrary systems.

The boundary study uses the seed-0 checkpoint, parameter tuple, seven rates, image-cluster bootstrap (20,000 draws, seed 2718), and two boundary configurations. Pad keeps zero padding; Crop center-crops to multiples of 32, excluding artificial support from allocation and metrics. CBSD68 is a sensitivity rerun; Manga109 \cite{Manga109} is a one-shot, previously unused external set. Figure~\ref{fig:gcrd-key-findings}(c) reports both regardless of sign. All four PSNR intervals exclude zero, and the gain survives Crop on CBSD68 ($+0.077$ dB) and Manga109 ($+0.046$ dB). The larger Pad effects indicate amplification by padding, while the positive Crop results show that padding is not the sole source of the gain.

\begin{table}[t]
\centering
\small
\setlength{\tabcolsep}{2.5pt}
\begin{tabular}{p{0.23\linewidth}p{0.36\linewidth}p{0.31\linewidth}}
\toprule
Study & Criterion & Result \\
\midrule
Checkpoints & All 3 positive; mean $\ge .10$ dB & $3/3$; mean $+.142$ dB \\
Hosts & $\ge10/12$ positive; all hosts positive & $12/12$; all CIs $>0$ \\
Stress test & Exact rows: mean $\le-1$, CI $<0$; unique-HF mean $\ge-.25$; exact PSNR CI $>0$ & 2 of 4; criterion not met \\
\bottomrule
\end{tabular}
\caption{Prespecified robustness and stress-test criteria. Results retain all seeds, rate cells, and interventions, including unfavorable outcomes.}
\label{tab:gcrd-gates}
\end{table}

The criteria in \cref{tab:gcrd-gates} separate empirical stability from a deliberately stronger interpretation test. The stress test fails that stricter criterion; we therefore neither retune the method nor remove low-rate cells or replace the reported intervention.

\subsection{Constructed Stress Test}
Before observing outcomes, we fixed the first 16 OST300 images, deterministic center crops, source and target regions, and three interventions at 10/25/50\%: an exact texture copy, its $(2,3)$-pixel cyclic shift, and a checkerboard-inverted high-frequency patch. We compared Haar-RD, unnormalized graph strength, a seeded random permutation of normalized strengths, and GCRD. All confidence intervals use 10,000 bootstrap draws and cluster the three rates by image. These interventions seek a counterexample; they do not estimate its prevalence under the natural-image distribution.

The exact-duplication intervention changes allocation in the hypothesized direction: GCRD removes 69.0 rows per duplicated target block and transfers 9.8 rows per block to the rest of the image. Because GCRD neither transfers source-block measurements to the target nor changes the decoder, exact copying does not establish measurement substitutability; it tests only sensitivity to repetition. Relative to Haar-RD, a random graph does not target the region and reduces PSNR by 0.859 dB; removing normalization overreacts, removing 128.4 target rows and losing 0.183 dB. Under exact duplication, the GCRD--Haar-RD PSNR interval crosses zero. GCRD also removes 23.8 rows from the unique high-frequency control, whose mean PSNR change is $-0.377$ dB. In this construction, coarse similarity responds to both repetition and unique periodic content. The result refutes a universal selective-substitutability interpretation but does not negate the average gains on the fixed natural-image benchmarks.

A distribution-level mechanism claim would require content-independent block sampling on held-out natural images, an oracle marginal value from additional unused rows, and a test of graph strength conditional on $h_i$. We do not substitute earlier development-set diagnostics for that experiment: such an oracle would test average predictive value, whereas the construction here establishes only non-universality.

\section{Computational Cost and Limitations}
Haar statistics cost $O(PN)$ time. Water-filling costs $O(PK)$ for the fixed $K=64$ bisection iterations used here, followed by $O(P\log P)$ deterministic largest-remainder projection. Exact graph construction costs $O(P^2N)$ time. Processing $c$ query blocks at once and retaining only strength and best-match vectors reduces working storage from the naive $O(P^2N)$ difference tensor to $O(PN+cP)$, without changing graph strength or integer allocation; tests compare a single full query chunk with $c=2$ elementwise.

On one RTX 3090, exact graph time is 0.64/1.37/8.69 ms for $512^2/1024^2/2048^2$ inputs; complete deterministic reconstruction takes 0.35/0.54/2.04 s and peaks at 0.17/0.47/1.68 GiB allocated GPU memory. These software measurements exclude physical acquisition and synchronization; full records remain in the audit package.

Audit repository: \url{https://github.com/jinzhangpku/GCRD}. The package includes the allocator, tests, selection and bootstrap inputs, a 34.0 MB FP16 host checkpoint, three Learned-MG checkpoints, and a deterministic $128^2$ case. On CPU, FP16 reproduces 35.8239 dB/0.954874 versus 35.8259 dB/0.954894 for FP32; across eight CBSD68 images and three rates, the absolute PSNR change is at most 0.0041 dB.

\paragraph{Scope of evidence.}
Table~\ref{tab:gcrd-gates} separates the multiseed, multi-host, and constructed studies. The audit package preserves their paired rows, hashes, bootstrap seeds, and implementation tests.

The method requires programmable two-stage acquisition and cannot serve one-shot sensors. Independent count-map recomputation requires numerical agreement; cross-device agreement and fallback transmission remain untested. Weak initial estimates can cause incorrect matches around text, boundaries, or shifted textures, as at 1\% on CBSD68. Pairwise matching is quadratic, and approximate search is untested. Three checkpoints do not characterize training variance. The evidence is limited to luminance reconstruction, not color, perceptual quality, or physical acquisition.

The Pad/Crop study is deliberately narrow. Cropping removes padding but also up to 31 rows and columns of genuine content; Table~\ref{tab:gcrd-allocator-comparison} applies the same rule to all four benchmarks, while the two-configuration study measures boundary sensitivity. Its intervals are conditional on one checkpoint and fixed benchmarks, not dataset sampling, training, or model-selection uncertainty. Manga109 shifts toward line art and text, but one corpus cannot establish broad out-of-distribution generalization. We therefore treat it as a sensitivity test rather than confirmatory evidence. The fixed configuration, code hashes, and paired observations are included in the audit package.

The unique-periodic intervention is one constructed counterexample, not an estimate of natural-image failure frequency. Coarse similarity is not conditional reconstruction error: aliased or periodic patches can match without an interchangeable source. Directed substitutability from withheld measurements would require a new allocator and fresh validation.

\FloatBarrier

\section{Conclusion}
Haar-RD converts a shared prefix reconstruction into exact integer counts and outperforms the tested matched controls without allocator or host training. GCRD adds 0.097 dB under the exact $\eta=0$ control, but non-identifiability, a low-rate failure, and a counterexample limit graph conditioning to an empirical claim.

\bibliography{aaai27}
\end{document}